\pdfoutput=1
\documentclass[10pt,twocolumn,letterpaper]{article}
\usepackage[letterpaper,margin=0.8in,columnsep=0.3in]{geometry}
\usepackage[T1]{fontenc}
\usepackage{newtxtext}
\usepackage{helvet}
\usepackage{courier}
\usepackage{placeins}
\usepackage{xcolor}
\usepackage[hyphens]{url}
\usepackage{graphicx}
\usepackage{natbib}
\bibpunct{(}{)}{;}{a}{}{,}
\usepackage{caption}
\usepackage{booktabs}
\usepackage{amsmath}
\usepackage{amssymb}
\usepackage{amsthm}
\definecolor{linkblue}{rgb}{0.21,0.49,0.74}
\usepackage[breaklinks,colorlinks,allcolors=linkblue]{hyperref}
\AtBeginDocument{\let\cite\citep}

\newtheorem{proposition}{Proposition}
\newcommand{\Se}{\mathrm{Se}}
\newcommand{\FA}{\mathrm{FA}}
\newcommand{\nadapt}{n_{\mathrm{adapt}}}
\newcommand{\nerr}{n_{\mathrm{err}}}
\newcommand{\ind}{\mathbf{1}}

\title{When Is Accuracy Enough? Verifiers as Replacements versus\\Verifiers as Tests under Correlated AI Experts}
\author{Md Shihabul Islam Shovo\textsuperscript{1}, Nishi Kanta Paul\textsuperscript{1}, Guanghui Wang\textsuperscript{2}\\
\textsuperscript{1}NIMISHES Lab, Bangladesh\\
\textsuperscript{2}Toronto Metropolitan University, Canada\\
{\small \texttt{shihabul900@gmail.com, nishikantapaul108@gmail.com, wangcs@torontomu.ca}}}
\date{}

\begin{document}

\maketitle

\begin{abstract}
AI systems increasingly pair an initial predictor with verifiers consulted at a cost. Verifiers are usually chosen by accuracy, yet errors are correlated, so a verifier failing on the same cases adds little. We show that whether accuracy is enough depends on how the verifier's output is used. If the system adopts the verifier's answer on disagreement, state-conditional expected losses suffice, and the problem is cost-sensitive learning to defer. If disagreement triggers abstention or escalation, the verifier acts as a test whose value depends on its sensitivity to the initial system's errors and its false-alarm rate; in multiclass tasks, sensitivity is governed by a coincident-error rate that correctness summaries do not identify. To estimate these characteristics when errors are rare, we propose the Shared-Detectability Model (SDM). It learns initial-system risk from ensemble-only data, represents each verifier by four parameters on shared detectability functions, onboards new verifiers by Bayesian updating, and falls back to independent estimation when the training verifiers reject shared structure. On MMLU-Pro with eleven language models, valuation that accounts for coincident errors improves net benefit by 6.8 per 1,000 questions over the strongest competence-based learner, and the gap persists as data grow. On RSNA radiographs, where disagreement escalates a read to a radiologist, SDM onboards a held-out verifier from 100 labeled cases with a gain of 3.0 per 1,000 over a development-selected comparator. Gains hold for verifiers resembling the training pool and on external VinDr-CXR radiographs after limited adaptation, but not reliably for unseen architectures or model families. The code is available at \url{https://github.com/Shihabul-Shuvo/SDM}.
\end{abstract}

\section{Introduction}

Deployed AI systems increasingly operate within a verification layer. An \emph{initial system}, either a single model or an ensemble of experts combined by a fixed aggregator, produces a prediction, and one of several \emph{verifiers} can be consulted at a cost before the prediction is acted upon. In a clinical imaging workflow, for example, a model's read may be kept, checked by a second classifier, or escalated to a radiologist; in language-model pipelines, the verifier may be another model or an LLM judge \cite{zheng2023judging}. In practice, verifiers are selected based on standalone accuracy and consulted when the initial system appears uncertain.

This practice implicitly assumes that a verifier's errors are unrelated to those of the initial system. Across more than 350 language models, \citet{kim2025correlated} found that two models agree on the same wrong answer about 60\% of the time when both err on one leaderboard dataset, and \citet{goel2025great} showed that mistakes become more similar as capability grows. Correlated errors let confident mistakes escape uncertainty-triggered checks and make an accurate verifier of little use if it fails on the same cases or repeats the same wrong answer, a long-recognized limit on dependent sources \cite{clemen1985limits}. We ask:
\begin{quote}
\emph{When is a verifier's accuracy a sufficient basis for deciding whether and which verifier to consult, and what must be estimated when it is not?}
\end{quote}

The answer depends on how the verifier's output is used. If the system adopts the verifier's answer whenever the two disagree, which we call the \emph{replacement} interface, the value of consulting depends only on the state-conditional expected loss of each, for any loss matrix; this is cost-sensitive learning to defer \cite{mozannar2020consistent,verma2023learning}. If disagreement instead triggers abstention or escalation to a human reader, the verifier acts as a \emph{test}, as in clinical testing thresholds \cite{pauker1980threshold}. Its value then depends on its sensitivity to the initial system's errors and its false-alarm rate on correct predictions. In multiclass tasks, sensitivity equals one minus the probability that the verifier reproduces the initial system's specific wrong answer, a \emph{coincident-error rate} that correctness summaries do not identify but a model of the verifier's full output does.

Estimating test characteristics is hard: initial-system errors are rare in the confident states where verification matters, and a new verifier comes with few labeled examples. We therefore propose the \emph{Shared-Detectability Model} (SDM), which learns the initial system's risk from ensemble-only records that need no verifier runs, represents each verifier by four parameters on shared detectability and false-alarm functions, onboards new verifiers by Bayesian updating, and falls back to independent estimation when nested validation rejects shared structure. Our main contributions are:
\begin{itemize}
\item \emph{Information sufficiency:} state-conditional expected loss suffices for replacement, binary tests need correctness given the initial system's state and predicted class, and multiclass tests need the coincident-error rate.
\item \emph{Estimator quality:} the SDM, which separates verifier-independent risk, shared detectability structure, and four verifier-specific parameters, with empirical-Bayes priors, Laplace onboarding, and a selected fallback.
\item \emph{Evaluation:} separate tests of the two on chest radiography and multiple-choice questions, with equal information and budgets, utility against a no-verification reference, external validation, and certified operating points.
\end{itemize}

\begin{figure*}[t]
\centering
\includegraphics[width=\textwidth]{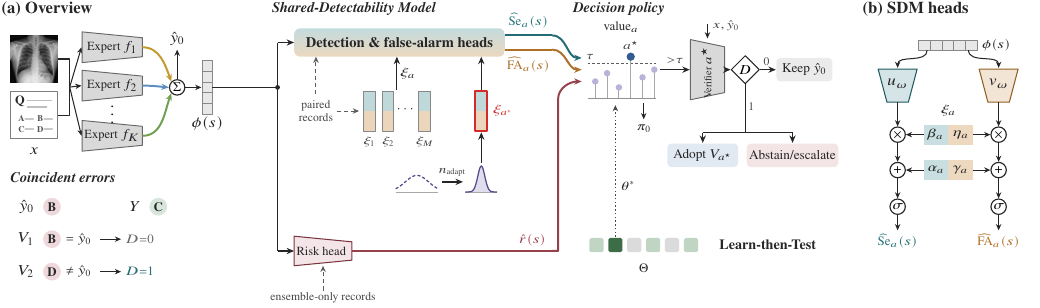}
\caption{(a) Overview. A new verifier $a^\ast$ (red) updates only $\xi_{a^\ast}$ from its prior (dashed); if $D{=}1$, replacement adopts the selected verifier's answer $V_{a^\star}$ and a test abstains or escalates. Left: $V_1$ repeats the wrong $\hat y_0$, so $D{=}0$. (b) Heads with shared $u_\omega, v_\omega$.}
\label{fig:overview}
\end{figure*}

\section{Related Work}

\paragraph{Learning to defer.} Learning to defer (L2D) trains a rejector that routes inputs to an expert when the expert is expected to incur lower loss, with consistent surrogates for one expert \cite{mozannar2020consistent} and for several \cite{verma2023learning}; team-aware training with query costs helps \cite{wilder2020learning}. Recent work addresses experts that are unseen or sparsely labeled through limited expert predictions \cite{hemmer2023learning}, adaptation to a new expert from a small context set \cite{tailor2024learning,ramgolam2025learning}, which resembles our onboarding but targets deferral loss rather than the detection of the initial system's errors, Bayesian expert representations \cite{strong2025expert}, role-indexed per-class competence profiles in Identity-Free Deferral \cite{strong2026identity}, and query-dependent, role-aligned competence in RACER \cite{strong2026racer}. These methods estimate competence, which we show suffices for replacement but not for tests.

\paragraph{Verification policies and LLM judges.} The closest prior work on test-type decisions is the weak--strong verification framework of \citet{kiyani2026when}, which accepts or rejects based on a cheap weak verifier or escalates to costly strong verification. It shows that optimal policies have a two-threshold structure, with online error control for a given weak verifier; our offline adaptation keeps the thresholds but not that guarantee. We instead select among several verifiers whose errors may coincide with those of the initial system and learn their test characteristics from scarce errors.

\paragraph{Correlated errors and dependence measures.} Evidence of correlated model errors \cite{kim2025correlated,goel2025great} has motivated pairwise dependence measures, including chance-adjusted error agreement (CAPA) \cite{goel2025great} and difficulty-conditioned co-failure and directional error alignment, which have been used to reweight verifier ensembles \cite{kuai2026statistical}. Analyses of judge panels and verifier cascades show that aggregate independence metrics miss pivotal queries \cite{shu2026blind} and that correlated gates face reliability ceilings \cite{han2026partially}; in agentic medical vision, tool and reasoning channels that share a corrupted input fail jointly, which caps the recall of disagreement checks \cite{paul2026coupled}. The quantity that governs test value in our setting is dependence conditional on the initial system's state and error, which pairwise summaries lack.

\paragraph{Rater models and risk control.} Estimating observer error rates without ground truth dates back to \citet{dawid1979maximum}, and \citet{whitehill2009whose} jointly models instance difficulty and labeler expertise, a structure close to our shared detectability function and verifier parameters. The SDM differs by conditioning on a known initial-system error, by separating detection from false-alarm functions, and by valuing verifiers through interface-specific utility rather than label accuracy. Learn-then-Test \cite{angelopoulos2025learn} calibrates a low-dimensional policy parameter to control a chosen risk with finite-sample guarantees.

\section{Problem Setting}

Given an input $x$, an initial system with experts $f_1,\dots,f_K$ ($K\ge1$) and a fixed aggregator produces a prediction $\hat Y_0$ and a pre-verification state $s$ with features $\phi(s)\in\mathbb{R}^p$. Let $E_0=\ind[\hat Y_0\neq Y]$ be the initial error and $r(s)=P(E_0{=}1\mid s)$ the initial-system risk. A policy may consult one of $M$ verifiers at cost $\kappa C_a$, with $\kappa$ fixed for all methods. An \emph{independent-answer} verifier returns its own answer $V_a$; the term names this interface and does not assume statistically independent errors. A judge instead returns a verdict on $\hat Y_0$. We write $D_a=1$ when the answer differs from $\hat Y_0$ or the judge rejects it, with sensitivity $\Se_a(s)=P(D_a{=}1\mid E_0{=}1,s)$ and false-alarm rate $\FA_a(s)=P(D_a{=}1\mid E_0{=}0,s)$. When $D_a{=}1$, the \emph{replacement} interface adopts $V_a$, whereas a \emph{test} interface intervenes by abstaining at cost $c_R$ or escalating at cost $c_E$. Without consultation, a policy keeps $\hat Y_0$ or, under a test interface, intervenes directly.

\paragraph{One loss for every policy.} Each case is charged the loss $L_{\mathrm{err}}$ of the initial error type if a wrong prediction is kept or adopted, $\kappa C_a$ once if a verifier is consulted, and the intervention cost $c\in\{c_R,c_E\}$ once if it abstains or escalates, plus the reviewer's error loss if an escalated case is resolved wrongly. Relative to keeping, intervening on an initial error therefore gains $B=L_{\mathrm{err}}-c$ and intervening on a correct prediction loses $H=c$. For binary escalation with $L_{\mathrm{FN}}=\rho$ and $L_{\mathrm{FP}}=1$, $(B,H)$ is $(\rho-c_E,c_E)$ for predicted negatives and $(1-c_E,c_E)$ for predicted positives; replacement gives $(\rho,1)$ and $(1,\rho)$. Policies minimize this loss under a budget on the fraction of consulted cases.

\section{The Sufficiency Hierarchy}

All quantities below are conditional on a state or a prespecified stratum, within which $r=P(E_0{=}1)$. Let $R_0$ and $R_a$ denote the expected losses of $\hat Y_0$ and $V_a$, and call $q_a(y,\hat y)=P(V_a{=}Y\mid Y{=}y,\hat Y_0{=}\hat y)$, over all class pairs, the \emph{correctness summary} of verifier $a$.

\begin{proposition}[Replacement]\label{prop:rep}
For an independent-answer verifier under replacement and any loss, the value of optional consultation is $G_a=\max(0,R_0-R_a-\kappa C_a)$. In a binary task, $R_0-R_a=rB\,\Se_a-(1-r)H\,\FA_a$ with replacement $(B,H)$.
\end{proposition}
Under replacement the final prediction always equals $V_a$, because $V_a=\hat Y_0$ whenever $D_a=0$. The state-conditional expected loss $R_a$ therefore suffices: state-conditional accuracy under 0--1 loss, and the confusion matrix for general losses. No assumptions on $r$ or dependence are needed.

\begin{proposition}[Binary test]\label{prop:bin}
In a binary task where the initial system predicts class $c$, $E_0{=}1$ if and only if $Y=1-c$, so that $\Se_a=P(V_a{=}1{-}c\mid Y{=}1{-}c)$ and $\FA_a=P(V_a{=}1{-}c\mid Y{=}c)$. The net benefit of a test action relative to keeping is
\begin{equation}
\mathrm{NB}_a=rB\,\Se_a-(1-r)H\,\FA_a-\kappa C_a .
\label{eq:nb}
\end{equation}
With $\bar e_a=r(1-\Se_a)+(1-r)\FA_a$ and $d_a=(1-\Se_a)-\FA_a$,
\begin{equation}
\mathrm{NB}_a=rB(1-\bar e_a)-(1-r)H\bar e_a-r(1-r)d_a(B-H)-\kappa C_a .
\label{eq:decomp}
\end{equation}
\end{proposition}
Valuation by marginal accuracy $1-\bar e_a$ therefore errs by $r(1-r)d_a(B-H)$, which vanishes only when the verifier errs equally often on initially wrong and initially correct cases or when $B=H$. The correctness summary within the initial system's stratum, as estimated by role-aligned methods \cite{strong2026racer}, recovers $(\Se_a,\FA_a)$, so in binary tasks a dedicated estimator can only be statistically better. For judges, \eqref{eq:nb} holds with the judge's own detection characteristics, which do not reduce to answer correctness.

\begin{proposition}[Multiclass test]\label{prop:multi}
For an independent-answer verifier with three or more classes, $\Se_a=1-\psi_a$ with the coincident-error rate $\psi_a=P(V_a{=}\hat Y_0\mid E_0{=}1)$. The correctness summary determines $\FA_a=1-P(V_a{=}Y\mid E_0{=}0)$ and $\delta_a=P(V_a{\neq}Y\mid E_0{=}1)$ but not $\psi_a$: every value in
\begin{equation}
0\le\psi_a\le\delta_a\quad\Longrightarrow\quad \Se_a\in[1-\delta_a,\,1]
\label{eq:psi}
\end{equation}
is attained by a joint distribution of $(Y,\hat Y_0,V_a)$ with the same summary. The conditional output model $P(V_a\mid Y,\hat Y_0)$ determines $\psi_a$.
\end{proposition}
For the construction, fix $P(Y,\hat Y_0)$ and $q_a$, and let a wrong $V_a$ equal $\hat Y_0$ with probability $\lambda$ and another wrong class otherwise. Every $\lambda\in[0,1]$ leaves $q_a$ unchanged and gives $\psi_a=\lambda\delta_a$, so equally correct verifiers can differ in test value by $rB\delta_a$. With $r=0.2$, $c_R=0.2$ ($B=0.8$, $H=0.2$), $\delta_a=0.5$, and $\FA_a=0.1$, $\lambda=1$ gives $\mathrm{NB}=0.064$ and $\lambda=0$ gives $0.144$. Table~\ref{tab:hierarchy} summarizes the hierarchy.

\begin{table}[t]
\centering
\small
\begin{tabular}{@{}p{2.25cm}@{\hspace{6pt}}p{4.15cm}@{\hspace{4pt}}c@{}}
\toprule
Interface & Sufficient quantity & Corr. \\
\midrule
Replacement & $R_a(s)$: accuracy (0--1 loss) or confusion matrix (general loss) & \checkmark \\
Binary test & $(\Se_a,\FA_a)$: correctness within the initial stratum & \checkmark$^{\dagger}$ \\
Multiclass test & $\Se_a=1-\psi_a$ and $\FA_a$, or $P(V_a\mid Y,\hat Y_0,s)$ & $\times$ \\
Judge verdict & the judge's own $(\Se_a,\FA_a)$ & $\times$ \\
Graded evidence & $P(O_a\mid E_0,s)$ & $\times$ \\
\bottomrule
\end{tabular}
\caption{Sufficiency hierarchy. Corr.: whether the correctness summary suffices; $^{\dagger}$only when conditioned on the initial system's state and predicted class.}
\label{tab:hierarchy}
\end{table}

\section{Shared-Detectability Model}

The SDM estimates the three quantities required by \eqref{eq:nb} and \eqref{eq:psi}, namely $r(s)$, $\Se_a(s)$, and $\FA_a(s)$, from data of very different abundance (Figure~\ref{fig:overview}). Their errors affect decisions unequally. If, in a state, $|\hat r-r|\le\epsilon_r$, $|\widehat{\Se}_a-\Se_a|\le\epsilon_{\Se}$, and $|\widehat{\FA}_a-\FA_a|\le\epsilon_{\FA}$ for every $a$, with estimates in $[0,1]$, then \eqref{eq:nb} gives
\begin{equation}
|\widehat{\mathrm{NB}}_a-\mathrm{NB}_a|\le rB\,\epsilon_{\Se}+(1-r)H\,\epsilon_{\FA}+(B+H)\,\epsilon_r ,
\label{eq:regret}
\end{equation}
direct intervention errs by at most $L_{\mathrm{err}}\epsilon_r$, and keeping is exact, so choosing among these actions loses at most twice the largest bound; for the budgeted policy, this holds per state for the $\tau$-penalized objective, not for the budget itself. Sensitivity errors, which rest on scarce labels, are damped by $r$, but risk errors are not, so the SDM learns $r$ from the most plentiful records and pools detectability to shrink $\epsilon_{\Se}$.

\paragraph{Risk head.} The risk $r_\theta(s)$ is a classifier fitted by binary cross-entropy on all \emph{ensemble-only} records $(s_i,E_{0,i})$, that is, out-of-sample initial-system outputs with labels, and calibrated by temperature scaling on the model-selection partition \cite{guo2017calibration}. These records require no verifier runs, and every baseline gets the same head.

\paragraph{Detection and false-alarm heads.} From paired records $(s_i,E_{0,i},a,D_{a,i})$, the SDM models
\begin{align}
\mathrm{logit}\,P(D_a{=}1\mid E_0{=}1,s)&=\alpha_a+\beta_a\,u_\omega(s),\label{eq:det}\\
\mathrm{logit}\,P(D_a{=}1\mid E_0{=}0,s)&=\gamma_a+\eta_a\,v_\omega(s),\label{eq:fa}
\end{align}
where $u_\omega,v_\omega:\mathbb{R}^p\to\mathbb{R}$ are low-capacity networks shared across verifiers that encode how detectable an initial error is in state $s$ and how prone a correct case is to false alarms. For independent answers in multiclass tasks, \eqref{eq:det} models $1-\psi_a(s)$; for judges, it models the rejection rate of initial errors. After removing verifier intercepts, the model imposes a rank-one interaction on the logit surface over states and verifiers (rank $k$ if $u_\omega$ is $k$-dimensional). Rank one keeps four parameters per verifier, which about 15 labeled errors can support; rank two is an ablation, and an independent fallback competes in model selection for heterogeneous pools. For identifiability, $u_\omega$ and $v_\omega$ are standardized to zero mean and unit variance over training states, and their signs are fixed so that $\beta_a$ and $\eta_a$ average positive over training verifiers.

\paragraph{Hierarchical prior.} The verifier parameters $\xi_a=(\alpha_a,\beta_a,\gamma_a,\eta_a)$ follow $\xi_a\sim\mathcal{N}(\mu+\Gamma m_a,\Sigma)$ with optional metadata $m_a$ such as model family and training-data overlap. We alternate between fitting $\omega$ and $\{\xi_a\}$ for a fixed prior and updating $(\mu,\Gamma,\Sigma)$ by Laplace-approximate marginal likelihood, with a diagonal $\Sigma$ whose variances are floored at 0.05.

\paragraph{Model selection and fallback.} Model comparison under misspecification can be confidently wrong where explanations are nearly equivalent \cite{shovo2026neurostate}, and a misspecified SDM can transfer negatively. We thus compare global per-verifier rates (G1), independent regularized state-conditional models per verifier (G2-ind), and the SDM (G3) by nested leave-one-verifier-out (LOVO) validation on the training verifiers only, using the held-out log-likelihood of each head and calibration on initially incorrect cases. The selected class is frozen before any new verifier is seen. Because selection is global, it guards against a pool-wide failure of shared structure, not poor transfer to one atypical verifier.

\paragraph{Onboarding.} For a new verifier $a^\ast$ with $\nadapt$ labeled cases, shared components stay frozen and only $\xi_{a^\ast}$ is updated:
\begin{equation}
\hat\xi_{a^\ast}=\arg\min_{\xi}\;\mathcal{L}^{(a^\ast)}(\xi)-\log\mathcal{N}(\xi;\mu+\Gamma m_{a^\ast},\Sigma),
\label{eq:onboard}
\end{equation}
where $\mathcal{L}^{(a^\ast)}$ is the Bernoulli negative log-likelihood of \eqref{eq:det} and \eqref{eq:fa}. The $\nerr$ cases with $E_0{=}1$ inform $(\alpha,\beta)$ and the remaining cases inform $(\gamma,\eta)$; with $\nerr=0$, $(\alpha,\beta)$ stay at the prior mean. A Laplace approximation at $\hat\xi_{a^\ast}$ gives the posterior covariance. If G2-ind was selected, the fallback is fitted on the same cases instead.

\section{Decision Policy and Certification}

For each candidate verifier, the policy computes the interface-specific value relative to keeping $\hat Y_0$ from $\hat r(s)$, $\widehat{\Se}_a(s)$, $\widehat{\FA}_a(s)$, and the losses, using Proposition~\ref{prop:rep} for replacement and \eqref{eq:nb} for tests. Direct intervention has value $\hat r\,L_{\mathrm{err}}-c$. The \emph{no-verification reference} $\pi_0$ keeps $\hat Y_0$ or intervenes directly, whichever has the larger estimated value; it uses $\hat r$ only. The policy consults $a^\star=\arg\max_a\mathrm{value}_a$ only if
\begin{equation}
\max_a \mathrm{value}_a>\max(0,\mathrm{value}_{\mathrm{direct}})+\tau,
\label{eq:consult}
\end{equation}
and otherwise follows $\pi_0$. The budget caps the fraction of consulted cases at 20\%; direct and disagreement-triggered interventions are not capped but are charged in the loss. The threshold $\tau\ge0$ meets the budget on \emph{unlabeled} model-selection states, so it uses no outputs of a held-out verifier, and $\kappa$ is never tuned. A conservative variant replaces $\widehat{\Se}_a$ and $\widehat{\FA}_a$ with lower and upper posterior quantiles, a heuristic without frequentist guarantee.

To bound harm, we certify an operating point $\theta$, a value of $\tau$ and a posterior quantile, from a family $\Theta$ of 24 settings frozen before calibration, with Learn-then-Test \cite{angelopoulos2025learn}. Among $n_c$ initially correct calibration units, $k(\theta)$ counts risk events: harmful replacements of a correct prediction under replacement, or unnecessary escalations and abstentions, direct or after a false alarm, under a test. We compute $p(\theta)=P(\mathrm{Bin}(n_c,\alpha)\le k(\theta))$ for $H_0\!:R(\theta)>\alpha$ and certify $\theta$ if $p(\theta)\le\delta/|\Theta|$ with $\delta=0.1$, so that with a probability of at least $1-\delta$ every certified setting satisfies $R(\theta)\le\alpha$. We deploy the certified setting with the largest calibration net benefit, or keep $\hat Y_0$ if none is certified. $R(\theta)$ bounds harm to correct predictions, not missed errors or overall safety; validity requires independent units, and certifying an onboarded verifier adds $n_c$ labels and verifier calls to its $\nadapt$ cases.

\section{Experimental Setup}

\paragraph{Chest radiography.} We use the RSNA Pneumonia Detection Challenge data \cite{shih2019augmenting}: 26,684 frontal radiographs, one per patient, of which 6,012 (22.5\%) carry a lung-opacity annotation. The task is binary opacity classification, not pneumonia diagnosis, and no policy sees bounding boxes. Because RSNA derives from NIH ChestX-ray14 \cite{wang2017chestx}, backbones use ImageNet rather than chest-radiograph pretraining. Patient-disjoint, label-stratified partitions allocate 9,339 images to expert and verifier training, 6,671 to policy training, 2,669 to model selection, 2,668 to harm calibration, and 5,337 to the final test. The initial system averages the temperature-scaled probabilities of DenseNet-121 \cite{huang2017densely}, ConvNeXt-T \cite{liu2022convnet}, and ViT-B/16 \cite{dosovitskiy2021image} experts trained on a fixed subset of 4,669 images. It reaches 84.7\% test accuracy (AUROC 0.893) with 817 errors, 452 of which are false negatives. Six verifiers (V1--V6) vary architecture and training-data overlap with the experts at the same training-set size (4,669 images): DenseNet-121 with 0, 50, and 100\% overlap, ConvNeXt-T with 25 and 75\%, and ViT-B/16 with 0\%. Their accuracies lie in a narrow band (82.7--84.4\%), but their sensitivities range from 0.20 to 0.45. The state comprises the expert probabilities, their mean and spread, the agreement pattern, the predicted class, the view position, and patient age and sex.

\paragraph{Language models.} For multiclass tests, we use the 12,032 test questions of MMLU-Pro \cite{wang2024mmlupro}, which span 14 categories with up to ten options, split into 4,813 policy-training, 1,805 model-selection, 1,805 harm-calibration, and 3,609 test questions. Answers of eleven open-weight instruction-tuned models from six families come from the per-question records of the Open LLM Leaderboard v2 \cite{fourrier2024open}, where each model picks the option with the highest five-shot log-likelihood (no chain-of-thought), and their softmax gives option probabilities. The initial system averages the option probabilities of Qwen2.5-7B, Llama-3.1-8B, and Falcon3-7B (44.6\% accuracy, 1,999 test errors). The eight verifiers form four pairs whose accuracies differ by at most five percentage points and whose first member shares a family with the initial system: Qwen2.5-14B and Phi-4 (L1, L2), Falcon3-10B and Gemma-2-27B (L3, L4), Qwen2.5-3B and Mistral-Nemo-2407 (L5, L6), and Llama-3.2-3B and Mistral-7B-v0.3 (L7, L8), with 30.6--53.6\% accuracy. The state comprises the three models' option probabilities, their mean with its entropy and top-two margin, the agreement pattern, and the question category.

\paragraph{External cohort.} We use the 15,000 labeled training radiographs from the Kaggle release of VinDr-CXR \cite{nguyen2022vindr}, each read by three radiologists. An image is considered positive when at least two readers mark lung opacity, consolidation, or infiltration (913 images, 6.1\%), an operational label that differs from RSNA opacity; lung opacity alone serves as a second mapping. A random sample of 1,000 images forms the only labeled development set, and 14,000 form an untouched test set; without patient identifiers, it is not used for certification.

\paragraph{Protocol.} P1 tests information sufficiency when disagreement triggers multiclass abstention, P2 tests estimator quality when onboarding a verifier under binary escalation, and a replacement control checks Proposition~\ref{prop:rep}. Onboarding uses outer LOVO: for each held-out verifier, the model class, hyperparameters, and primary comparator are selected by nested LOVO on the remaining verifiers and frozen before $\nadapt$ cases of the held-out verifier (100 by default; 25 to all in Figure~\ref{fig:results}c) are drawn from the policy-training partition. The held-out verifier then competes for consultation with the remaining training verifiers (five on RSNA, seven on MMLU-Pro), which use the full policy-training partition. Each $\nadapt$ is drawn 10 times per verifier, identically across methods, keeping draws without errors; transfer is also tested by holding out whole architectures (RSNA) or model families (LLMs). Ensemble-only records for $\hat r$ come from policy training plus, for RSNA, the 4,670 expert-unseen images; paired records come from policy training; temperature scaling and all selection use the model-selection partition; harm-calibration labels serve only Learn-then-Test after every policy is frozen. Consultation costs $\kappa C_a$ are 0.002--0.003 (RSNA, GPU latency) and 0.001--0.009 (LLMs, parameter count). Losses are in false-positive units: a miss costs $\rho=5$, and review ($c_E=0.3$) and abstention ($c_R=0.2$) cost less than any error; as these are not clinically validated, we vary $\rho\in\{1,2,5,10\}$, $c_R\in\{0.1,0.2,0.3\}$, and reviewer error.

\paragraph{Baselines.} Controls are confidence routing and accuracy-based selection. Dependence-aware baselines are calibrated naive Bayes on input-only difficulty features, CAPA-based selection \cite{goel2025great}, and directional error agreement \cite{kuai2026statistical}. Fully informed learners are an outcome stacker with verifier embeddings, cost-sensitive multi-expert L2D \cite{verma2023learning}, L2D-Pop \cite{tailor2024learning}, EA-L2D \cite{strong2025expert}, Identity-Free Deferral (IFD) \cite{strong2026identity}, RACER \cite{strong2026racer}, and a per-verifier weak--strong two-threshold policy \cite{kiyani2026when}; the deferral and weak--strong methods are offline adaptations that do not inherit their original guarantees. Competence-based learners enter \eqref{eq:nb} through one mapping. Each estimates role-conditional competence $\hat c_a(s,e)=P(V_a{=}Y\mid s,E_0{=}e)$ from the same records, and we set $\widehat{\FA}_a=1-\hat c_a(s,0)$ and $\widehat{\Se}_a=1-\lambda\{1-\hat c_a(s,1)\}$. In binary tasks $\lambda=1$ and the mapping is exact (Proposition~\ref{prop:bin}). In multiclass tasks, $\lambda$ is one coincidence factor fitted on the pooled training verifiers, so equally competent verifiers get equal sensitivity, as Proposition~\ref{prop:multi} implies for any learner restricted to correctness summaries. Two pooled detection models fit $P(D_a{=}1\mid E_0,s)$ directly: an MLP with verifier embeddings, of which onboarding fits only the new one, and a hierarchical logistic model with verifier-specific random coefficients. All learners get the same features, $\hat r(s)$, records, budgets, calibration, and 50 hyperparameter trials.

\paragraph{Metrics and statistics.} Net benefit (NB) per 1,000 cases is the loss reduction relative to $\pi_0$. Recovery is relative to a stratum oracle that runs the same budgeted policy with $r$, $\Se_a$, and $\FA_a$ computed from test labels and verifier outputs within strata of $\hat r$ and predicted class; it is a reference, not an upper bound, since knowing each case's $E_0$ would gain 60.2 and 190.1 per 1,000 over $\pi_0$ on MMLU-Pro and RSNA. We average realized losses over seeds and onboarding draws, never predictions; confidence intervals from 2,000 paired bootstrap resamples of test cases, applied jointly across methods and folds, reflect test-case sampling only. P1 and P2 are Holm-adjusted, and equivalence is claimed only through two one-sided tests (TOST) with a margin of 2.0 per 1,000. The risk head, $u_\omega$, and $v_\omega$ are two-layer MLPs of width 32, and verifier parameters are fitted by L-BFGS.

\section{Results and Discussion}

\begin{figure*}[t]
\centering
\includegraphics[width=\textwidth]{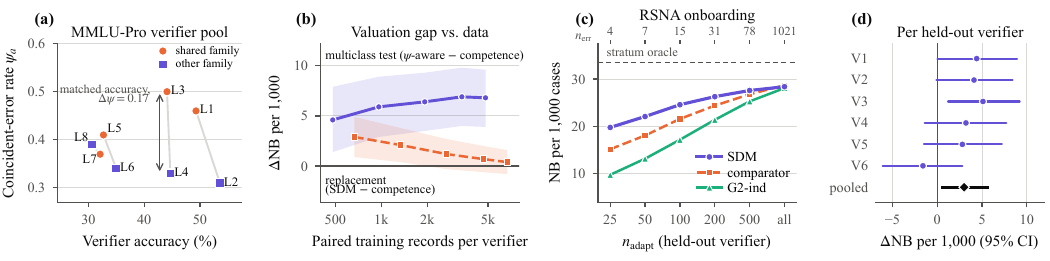}
\caption{(a) Accuracy versus coincident-error rate $\psi_a$ of the MMLU-Pro verifiers; lines join accuracy-matched pairs. (b) Paired valuation gap versus training size under replacement (RSNA) and multiclass abstention (MMLU-Pro), with 95\% bands. (c) RSNA net benefit over $\pi_0$ versus $\nadapt$; the top axis gives labeled initial errors $\nerr$. (d) Gain of SDM over the comparator per held-out verifier at $\nadapt=100$.}
\label{fig:results}
\end{figure*}

\begin{table}[t]
\centering
\small
\begin{tabular}{@{}l@{\hspace{5pt}}r@{\hspace{5pt}}r@{\hspace{9pt}}r@{\hspace{5pt}}r@{}}
\toprule
 & \multicolumn{2}{c}{MMLU-Pro (P1)} & \multicolumn{2}{c}{RSNA (P2)} \\
\cmidrule(r{7pt}){2-3}\cmidrule(l{2pt}){4-5}
Method & NB & Rec. & NB & Rec. \\
\midrule
Always keep & $-$382.9 & -- & $-$255.8 & -- \\
Always abstain / escalate & $-$29.0 & -- & $-$64.0 & -- \\
Risk-based reference $\pi_0$ & 0.0 & -- & 0.0 & -- \\
\midrule
Confidence routing & 19.6 & 41 & 9.7 & 29 \\
Accuracy-based selection & 22.3 & 47 & 12.4 & 37 \\
\midrule
Calibrated naive Bayes & 25.2 & 53 & 14.1 & 42 \\
CAPA selection & 24.9 & 53 & 13.6 & 41 \\
Directional agreement & 27.8 & 59 & 15.0 & 45 \\
\midrule
Outcome stacker & 29.4 & 62 & 19.3 & 58 \\
Cost-sensitive L2D$^\dagger$ & 26.7 & 56 & 15.8 & 47 \\
L2D-Pop$^\dagger$ & 27.3 & 58 & 17.6 & 53 \\
EA-L2D$^\dagger$ & 27.9 & 59 & 18.4 & 55 \\
IFD$^\dagger$ & 28.4 & 60 & 19.7 & 59 \\
RACER$^\dagger$ & 30.1 & 64 & 20.8 & 62 \\
Weak--strong two-threshold$^\dagger$ & 25.8 & 55 & 16.9 & 50 \\
\midrule
Pooled detection MLP & 35.1 & 74 & 21.1 & 63 \\
Hierarchical logistic & 34.6 & 73 & 22.0 & 66 \\
\midrule
Dev.-selected comparator & 30.1 & 64 & 21.6 & 64 \\
\midrule
G2-ind fallback (ours) & 35.9 & 76 & 17.2 & 51 \\
SDM (ours) & \textbf{36.9} & \textbf{78} & \textbf{24.6} & \textbf{73} \\
\midrule
\textit{Stratum oracle} & \textit{47.3} & \textit{100} & \textit{33.5} & \textit{100} \\
\bottomrule
\end{tabular}
\caption{Net benefit (NB): loss reduction per 1,000 cases relative to the risk-based no-verification policy $\pi_0$, whose loss is 171.0 (P1) and 236.0 (P2); raw loss is that loss minus NB. Rec.: share of the stratum oracle's NB. P1: multiclass abstention, $c_R{=}0.2$, full training data. P2: binary escalation, $\rho{=}5$, $c_E{=}0.3$, $n_{\mathrm{adapt}}{=}100$, pooled over held-out verifiers. Comparators are selected on development data among competence-based learners (P1) and among all fully informed learners (P2). $^\dagger$Adapted to verifier selection.}
\label{tab:main}
\end{table}

\paragraph{Information: coincident errors are invisible to correctness summaries.} Utility is measured against $\pi_0$, a strong reference: on MMLU-Pro, always keeping loses 553.9 per 1,000 questions and always abstaining 200.0, whereas $\pi_0$ loses 171.0 (Table~\ref{tab:main}). In the LLM pool, verifiers with almost equal accuracy differ markedly in how often they repeat the ensemble's wrong answer: L3 and L4 differ by 0.6 accuracy points but by 0.17 in $\psi_a$, and the member sharing a family with the initial system has the higher $\psi_a$ in three of four pairs (Figure~\ref{fig:results}a). Valuation that models $\psi_a$ reaches 36.9 per 1,000 questions, against 30.1 for the strongest learner restricted to correctness summaries (RACER, which is also the development-selected comparator), a paired gain of 6.8 [3.9, 9.6] (Holm-adjusted $p<0.001$). This gain is evidence against the restricted representation rather than for the SDM, which the independent fallback (35.9; SDM minus fallback 1.0 [$-$0.8, 2.8]) and the pooled detection models (35.1 and 34.6) nearly match. Unlike the replacement gap, the gap does not shrink with more data (Figure~\ref{fig:results}b). It is 3.2 [0.9, 5.6] at $c_R=0.1$ and 5.9 [2.8, 8.9] at $c_R=0.3$. With the same two-layer MLP, features, data, and tuning for every target, retaining coincidence information is worth 6.0 [3.3, 8.8] per 1,000: correctness with a pooled coincidence factor reaches 29.6, a verifier-specific factor of 34.2, and direct detection heads 35.6, matched by a conditional output model (35.4). Simulating eight equally correct verifiers that repeat the wrong answer with probabilities from 0 to 1 gives the same ordering.

\paragraph{Binary tests and the replacement control.} In the RSNA pool, the most accurate verifier (V3, 84.4\%) has the lowest sensitivity (0.20), because it shares architecture and training data with an expert. Marginal accuracy and single-verifier test value order 10 of 15 verifier pairs differently, and accuracy-based selection recovers only 37\% of the stratum oracle. With full data, valuation by marginal competence reaches 21.9 per 1,000, against 28.1 for state-conditional competence and 28.4 for the SDM, as Proposition~\ref{prop:bin} predicts once conditioning removes the bias term in \eqref{eq:decomp}. Proposition~\ref{prop:rep} holds to numerical precision in 60,000 simulated configurations (largest deviation $3.6\times10^{-15}$), and under replacement, the SDM's early advantage over state-conditional competence (2.9 per 1,000 with 667 records) shrinks to 0.4 [$-$0.8, 1.6] on the full partition, where TOST establishes equivalence (90\% CI [$-$0.6, 1.4]; Figure~\ref{fig:results}b), reflecting pooling rather than dependence information.

\paragraph{Estimator quality: onboarding with few labeled errors.} On RSNA, SDM onboards a held-out verifier from 100 labeled cases, which contain about 15 initial errors, and reaches 24.6 per 1,000 cases against 21.6 for the development-selected comparator (hierarchical logistic in three folds, RACER in two, and the outcome stacker in one). The gain of 3.0 [0.5, 5.6] (Holm-adjusted $p=0.019$) corresponds to a stratum-oracle recovery of 73\% versus 64\%. Across the 60 verifier--draw pairs, with 7--24 labeled errors each, the paired gain has a median of 3.1 (interquartile range 0.9--5.4) and is positive in 46; at $\nadapt=25$, with 0--9 errors and two draws without any, the median is 4.2 ($-$0.6--9.1) and 41 are positive. Against ordinary pooling, the SDM gains 3.5 [1.0, 6.0] over the pooled detection MLP and 2.6 [0.1, 5.1] over hierarchical logistic, whose shrinkage captures part of the benefit. The gain is largest at $\nadapt=25$ (4.6 [1.4, 7.9]) and disappears with the full partition ($-$0.3 [$-$1.8, 1.2], within the non-inferiority margin; Figure~\ref{fig:results}c). At this operating point, the SDM consults on 19.7\% of test radiographs and escalates 12.5\% (8.1\% directly and 4.4\% after disagreement), against 9.8\% direct escalations under $\pi_0$. On the LLM pool, where 100 labeled questions already contain about 55 initial errors, the gain shrinks to 0.6 [$-$1.8, 3.0].

\paragraph{Sources of the gain.} Ablations support shared detectability. The SDM improves held-out detection log-likelihood over the independent fallback ($-$0.571 versus $-$0.602 per error case) with fewer verifier-specific parameters, and nested selection chooses the rank-one SDM in all six RSNA folds and in seven of eight LLM folds; rank two gives no reliable gain, which reflects model selection under finite data rather than a rank-one truth. Removing the shared functions costs 5.7 per 1,000 and removing the hierarchical prior costs 3.1, whereas removing metadata is neutral with only five training verifiers. Fitting $\hat r$ on paired records only costs 7.7, because calibration error in the highest-confidence tercile rises from 0.009 to 0.041; this measures the value of the additional risk records, and giving every method the paired-only risk head still leaves a gain of 2.7 [0.2, 5.2].

\paragraph{Transfer.} The gain is positive for five of six held-out verifiers (Figure~\ref{fig:results}d). The exception, V6, is the only transformer verifier; its detection logits fit the shared function poorly (held-out log-likelihood $-0.63$ versus $-0.57$ on average), and its gain is positive in only 3 of 10 draws. Holding out a whole architecture lowers the gain to 1.5 [$-$0.8, 3.8], positive for DenseNet (1.9) and ConvNeXt (2.4) but not for the single ViT verifier; holding out an LLM family gives 0.2 [$-$2.4, 2.9]. Simulations with known detectability structure explain this pattern: sharing is decisive when verifiers follow one shared function, the SDM's advantage over hierarchical logistic grows from 1.1 at 25 cases to 4.0 at 400 with 30 state features, and for a new verifier that depends on a different function, independent fits overtake both while the SDM's 90\% intervals cover only 31--45\% of states. On VinDr-CXR, the RSNA ensemble reaches 87.9\% accuracy (AUROC 0.812). The frozen policy exceeds the budget, consulting on 27.4\% of cases, because $\tau$ and $\hat r$ were set on RSNA; net benefit falls to 5.2 per 1,000 for the SDM and 4.6 for the comparator, a difference of 0.6 [$-$1.5, 2.7]. With the 1,000 labeled development images, recalibrating $\hat r$ alone raises the SDM to 11.8, as \eqref{eq:regret} suggests for risk errors, and re-onboarding all verifiers, with $\tau$ reset to the budget on unlabeled development states, brings it to 13.9 against 11.2 for the equally adapted comparator, a gain of 2.7 [0.4, 5.1]. With lung opacity alone as the label, the gain is 2.1 [$-$0.4, 4.6].

\paragraph{Utility sensitivity and certification.} The RSNA gain grows with the cost of a missed opacity, from 0.2 [$-$1.5, 1.9] at $\rho=1$ and 1.2 [$-$0.7, 3.1] at $\rho=2$ to 4.3 [1.1, 7.6] at $\rho=10$, and is 2.3 [$-$0.2, 4.8] with uniform 10\% reviewer error, 2.1 [$-$0.4, 4.6] when reviewers err on 20\% of the riskiest third of cases and 5\% otherwise, and 2.6 [0.1, 5.1] when they err on 15\% of initial errors and 2\% of correct cases. A posterior-risk policy that may act after either verifier outcome gains only 0.4 [$-$0.3, 1.1] on RSNA and 0.7 [0.1, 1.3] on MMLU-Pro over the prescribed workflow, as simulations with known probabilities anticipate. Learn-then-Test on the RSNA replacement interface uses 2,668 calibration radiographs, 2,260 of them initially correct. Every certified setting keeps the test harmful-flip rate below its target: 1.21\% at $\alpha=2\%$, 0.74\% at $\alpha=1\%$, and 0.36\% at $\alpha=0.5\%$. Certification has a cost: the share of errors corrected falls from 10.1\% without certification to 9.3\%, 6.6\%, and 3.2\%.

\paragraph{Limitations.} Results rest on small verifier pools, and intervals do not cover future verifier populations; applicability to new architectures and clinical settings needs further study. Costs and $\kappa$ are utility assumptions, not clinically validated values, and escalation is assumed correct except in sensitivity analyses. LLM answers are five-shot log-likelihood choices, and the models may have seen MMLU-Pro. Estimators are assessed by held-out log-likelihood and net benefit, not per-head test analyses, and direct regression of realized net benefit, $f_\theta(s,a)-\kappa C_a$, is not evaluated; it must be refitted for every utility and cannot use ensemble-only records. We do not evaluate judge verdicts empirically, generated answers, a multiclass medical task, or larger pools of independently trained verifiers, and adapted baselines are not re-validated on their original tasks. Certification assumes independent calibration units and excludes distribution shift.

\section{Conclusion}

Whether a verifier's accuracy is enough depends on the decision interface. Under replacement, state-conditional expected loss (accuracy under 0--1 loss) suffices. When disagreement triggers abstention or escalation, value depends on sensitivity to the initial system's errors and on false alarms, which correctness summaries determine in binary tasks but not in multiclass tasks or for judges. The Shared-Detectability Model helps when errors are scarce and verifiers share structure, but simulations and the transformer verifier show that atypical verifiers need per-verifier checks. For clinical workflows, the RSNA experiments evaluate the verification step of an agent (keeping a read, consulting another model, or escalating to a radiologist), not a deployed system. Net benefit charges every escalation, so gains are net of unnecessary referrals, which Learn-then-Test can cap directly; the external cohort shows that risk must be recalibrated first, and prospective evaluation is needed to establish clinical significance. Verifiers should thus be valued under the deployed interface, after measuring how often they repeat the initial system's errors.

\section{Data and Code Availability}

The RSNA and VinDr-CXR data are public on Kaggle under the competition rules (\url{https://www.kaggle.com/c/rsna-pneumonia-detection-challenge}, \url{https://www.kaggle.com/c/vinbigdata-chest-xray-abnormalities-detection}), and MMLU-Pro and the gated Open LLM Leaderboard v2 details are on Hugging Face (\url{https://huggingface.co/datasets/TIGER-Lab/MMLU-Pro}, \url{https://huggingface.co/open-llm-leaderboard}); leaderboard records are not redistributed. Code for data partitions, training, simulations, and evaluation is available at \url{https://github.com/Shihabul-Shuvo/SDM}.

\FloatBarrier
\bibliographystyle{aaai2027}
\begin{small}
\bibliography{references}
\end{small}

\end{document}